\documentclass[letterpaper]{article} 
\usepackage[preprint]{aaai2027}
\usepackage[hyphens]{url}  
\usepackage{graphicx} 
\usepackage{natbib}  
\usepackage{caption} 
\usepackage{algorithm}
\usepackage{algorithmic}
\usepackage{amsmath}
\usepackage{amssymb}
\usepackage{newfloat}
\usepackage{listings}
\DeclareCaptionStyle{ruled}{labelfont=normalfont,labelsep=colon,strut=off} 
\floatstyle{ruled}
\newfloat{listing}{tb}{lst}{}
\floatname{listing}{Listing}

\usepackage{booktabs}

\title{Pairwise-Guided Image Stylization with Dual-Path Pairwise Guidance}
\author{
    Bingjie Gao\textsuperscript{\rm 1}\equalcontrib,
    Shuochen Chang\textsuperscript{\rm 1}\equalcontrib,
    Qingyang Liu\textsuperscript{\rm 1},
    Shuai Yang\textsuperscript{\rm 1},\\
    Fengjun Guo\textsuperscript{\rm 2},
    Li Niu\textsuperscript{\rm 1}\corresponding
}
\affiliations{
    \textsuperscript{\rm 1}Shanghai Jiao Tong University\\
    \textsuperscript{\rm 2}INTSIG Information Co., Ltd\\
    \{whynothaha, csc1332741686, narumimaria, yang\_shuai, ustcnewly\}@sjtu.edu.cn,\\
    fengjunguo@intsig.net
}

\begin{document}

\maketitle

\begin{abstract}
Exemplar-based style transfer is commonly formulated as a triplet, in which a single reference image must specify the target style while inevitably entangling it with reference content. We present \textbf{PairStyle}, a style-specialized quadruplet framework that instead learns the transformation from a before--after exemplar pair and applies it to a new input image. Built on a pretrained multi-image editing Diffusion Transformer, PairStyle introduces \emph{Dual-Path Pair Conditioning}: token-level cross-attention transfers fine-grained local style changes, while global style modulation controls holistic color, illumination, and atmosphere. Both paths jointly condition on the ordered exemplar pair and the input image, enabling transformation-aware generation with a fixed, content-agnostic text instruction. We further construct approximately 68K transformation-consistent quadruplets for style change and makeup transfer through video-based and keyword-driven editing with automated alignment and consistency verification. Experiments against triplet style-transfer methods, specialized makeup-transfer methods, and general quadruplet editors demonstrate that PairStyle achieves a strong balance between transformation fidelity and content preservation on both style change and makeup transfer. It also generalizes effectively to the public ImgEdit style-change benchmark without additional fine-tuning. Ablation studies validate the effectiveness of quadruplet supervision and the complementary contributions of the two conditioning paths. Data and code are released at \url{https://github.com/bcmi/Style-Transfer-PairStyle}.
\end{abstract}


\section{Introduction}
\label{sec:intro}

Exemplar-based style transfer aims to reproduce the visual appearance of a reference while preserving the structure of a content image.
Most existing methods follow a \emph{triplet} paradigm $(I_{\text{style}}, I_{\text{input}}, I_{\text{output}})$, in which a single reference image specifies the target style~\cite{wang2024instantstyle,xing2024csgo,gao2025styleshot}.
This formulation is inherently ambiguous: the reference entangles style with its particular objects and layout, leaving the model to infer which colors, textures, materials, or illumination changes should be transferred.
Consequently, a model may copy reference content, transfer only part of the intended style, or alter the input structure.

A before--after exemplar provides a more explicit specification.
It leads to the \emph{quadruplet} formulation
$(I_{\text{before}}, I_{\text{after}}, I_{\text{input}}, I_{\text{output}})$, where the model must infer the transformation from the exemplar pair and apply it to a new input.
This formulation is closely related to visual in-context editing, including RelationAdapter~\cite{gong2026relationadapter}, InstaManip~\cite{lai2025unleashing}, Edit Transfer~\cite{chen2025edit}, and PairEdit~\cite{lu2026pairedit}.
Although these methods demonstrate the potential of pair-based editing, they leave two key challenges unresolved: how to model both fine-grained local style changes and holistic global appearance changes, and how to construct quadruplets whose two before--after pairs share the same transformation.

Existing pair-based methods address the first challenge only partially.
RelationAdapter and PairEdit introduce dedicated relation-transfer or semantic-variation mechanisms, but do not exploit the strong editing prior and native multi-image conditioning of recent large in-context editing backbones.
InstaManip and Edit Transfer adopt more general in-context learning architectures, yet are trained for heterogeneous manipulation relations rather than style transfer.
They therefore lack an explicit division between \emph{local style}---such as texture, fine-grained color, and region-specific makeup---and \emph{global style}---such as palette, illumination, and overall atmosphere and makes it difficult to capture style as a generic visual relation while preserving the structure.

Data construction presents a second, equally important limitation.
A valid quadruplet requires two complete before--after pairs that share the same transformation but depict different content.
RelationAdapter derives two relation pairs by cropping a single pair, which can sacrifice content completeness and restrict scene diversity.
Edit Transfer and InstaManip instead manually match two pairs, but visual similarity alone cannot strictly guarantee that they realize an identical style transformation.

To address these limitations, we propose \textbf{PairStyle}, a style-specialized quadruplet framework built on the strong pretrained multi-image editing prior of Qwen-Image-Edit~\cite{wu2025qwen}.
PairStyle introduces \emph{Dual-Path Pair Conditioning} to model the demonstrated transformation at two complementary scales.
\textbf{Local Style Attending} uses token-level cross-attention over the ordered exemplar pair and the input image to transfer spatially varying details while retaining input structure.
\textbf{Global Style Modulation} predicts layer-wise affine modulation from their global descriptors to control holistic color, illumination, and atmosphere. Both paths jointly condition on $(I_\text{before}, I_\text{after}, I_\text{input})$ to infer the relative change using only a fixed, content-agnostic instruction.

We further construct a large-scale dataset in which transformation consistency is enforced by both generation design and automated verification.
For style change, a single edit is applied to an entire camera-controlled video, so distinct frames preserve complete scene content and share the same transformation despite their different layouts.
For makeup transfer, two complete face images are independently edited under the same makeup instruction, followed by cross-identity consistency and content-preservation checks.
Instruction-alignment and temporal- or editing-consistency verification remove unreliable samples.
The resulting dataset contains approximately 68K quadruplets, including 50K style-change and 18K makeup-transfer samples.

Experiments show that PairStyle consistently improves both transformation fidelity and content preservation over triplet style-transfer methods and general quadruplet editors.
On our style-change test set, it improves the second-best Gram Distance and CSD Score by 15.5\% and 17.4\%, respectively.
It also achieves the best CSD, identity preservation, aesthetic quality, and structural preservation on makeup transfer, and generalizes without fine-tuning to the public ImgEdit style-change benchmark.

Our contributions are summarized as follows:
\begin{itemize}
    \item We formulate exemplar-based style transfer as a \textbf{style-specialized quadruplet task}, using a before--after pair to specify the intended transformation and reduce the style--content ambiguity of single-reference triplets.

    \item We propose \textbf{Dual-Path Pair Conditioning} on top of a strong in-context editing backbone, combining local style attending and global style modulation to transfer fine-grained and holistic style changes while preserving input structure.

    \item We construct a \textbf{large-scale, transformation-consistent quadruplet dataset} for style change and makeup transfer. Its video-based and keyword-driven pipelines preserve complete source content and enforce the same transformation across temporally separated views or different identities through automated verification.
\end{itemize}


\section{Related Work}
\label{sec:related_work}

\subsection{Single-Reference Style Transfer}

Generative image editing has evolved from task-specific models to broadly conditioned pretrained systems. InstructPix2Pix~\cite{brooks2023instructpix2pix} and ControlNet~\cite{zhang2023adding} enable instruction- and structure-guided editing, and unified models such as Qwen-Image-Edit combine image understanding and generation~\cite{wu2025qwen,liu2026breaking}. Within this landscape, reference-based style transfer and painterly harmonization use visual exemplars to guide appearance~\cite{hong2024arbitrary,lu2023painterly,cao2023painterly}.

Recent diffusion approaches use specialized style representations and injection mechanisms: InstantStyle~\cite{wang2024instantstyle} applies layer-specific feature injection, CSGO~\cite{xing2024csgo} separates content and style branches, StyleShot~\cite{gao2025styleshot} learns a lightweight style adapter, and USO~\cite{wu2025uso} disentangles style and subject representations through reward learning.

Makeup transfer is a region-sensitive form of style transfer. FLUX-Makeup~\cite{zhu2025flux}, Stable-Makeup~\cite{zhang2025stablemakeup}, FRAM~\cite{gao2026diffusion}, and SHMT~\cite{sun2024shmt} improve transfer fidelity and identity preservation through diffusion generation, facial-region modeling, or hierarchical representations. Despite their different designs, these style and makeup methods use a single reference $I_{\text{style}}$ to produce $I_{\text{output}}$ from $I_{\text{input}}$. Because the reference entangles style and content, the intended transformation remains implicit. PairStyle instead exposes it through a before--after exemplar.

\subsection{Pair-based In-Context Image Editing}

Pair-based editing specifies a transformation with a source--target exemplar, an idea originating from Image Analogies and recently revisited in visual in-context editing~\cite{hertzmann2023image,sui2026context}. RelationAdapter~\cite{gong2026relationadapter} learns relations with a lightweight DiT adapter; InstaManip~\cite{lai2025unleashing} uses group self-attention and relation regularization; Edit Transfer~\cite{chen2025edit} LoRA-tunes on four-panel composites; and PairEdit~\cite{lu2026pairedit} models semantic variations through guidance-based noise prediction and separate semantic and reconstruction LoRAs.

These methods demonstrate pair-based editing but are not specialized for style transfer. RelationAdapter and PairEdit use dedicated relation modules or pair-specific optimization, whereas InstaManip and Edit Transfer target heterogeneous manipulations without explicitly separating local and global style changes. Their data may also provide limited transformation consistency: crops can lose complete content, while semantically matched pairs need not share the same transformation. PairStyle instead builds on Qwen-Image-Edit's native multi-image prior~\cite{wu2025qwen}, combines local style attending with global style modulation, and constructs verified, content-complete quadruplets with consistent transformations.


\begin{figure*}[t]
    \centering
    \includegraphics[width=\linewidth]{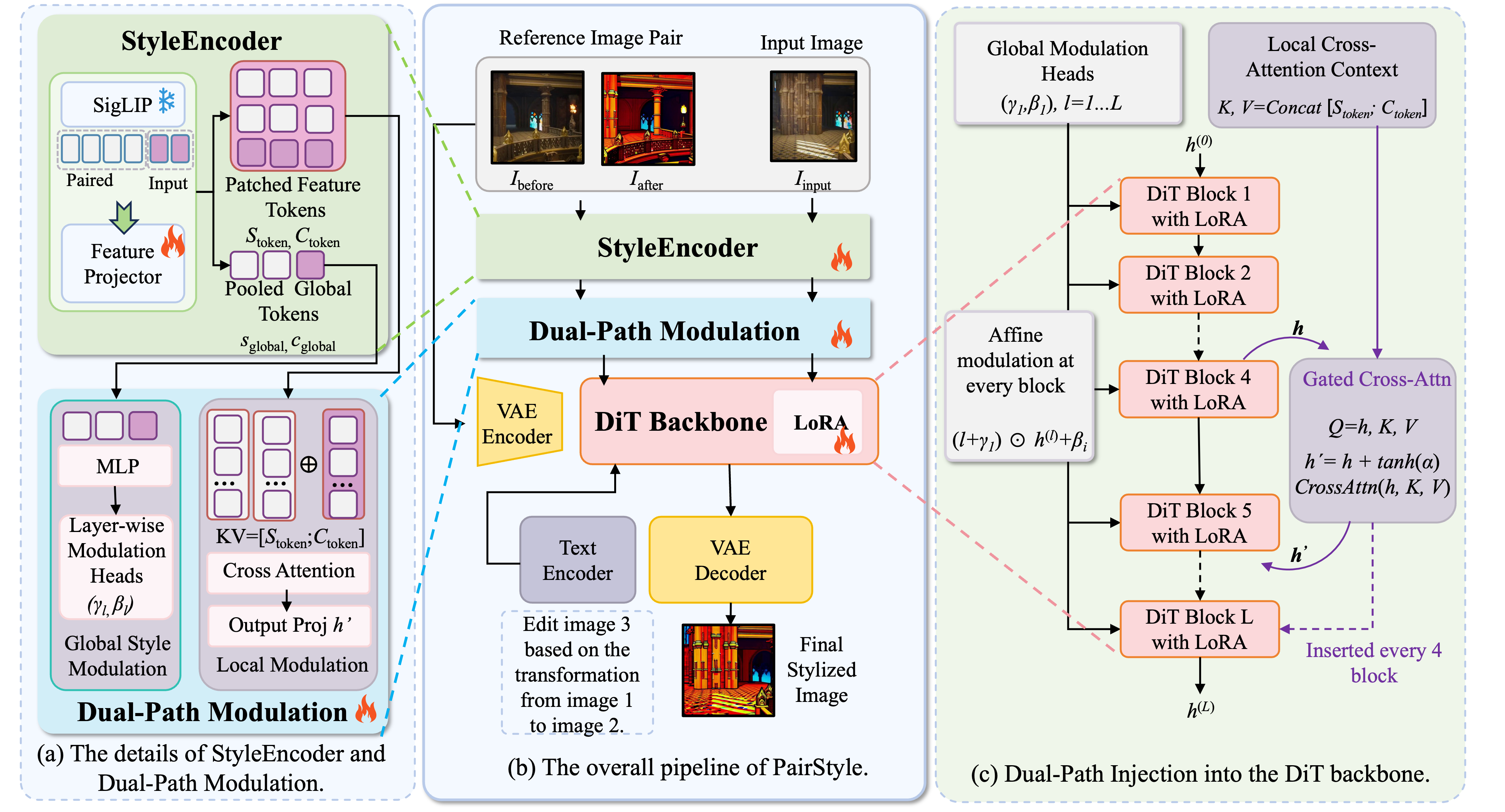}
    \caption{\textbf{PairStyle overview.} The ordered exemplar and input provide patch tokens for gated local cross-attention and pooled descriptors for global affine modulation. Both paths condition a LoRA-adapted DiT alongside its native VAE inputs and a fixed instruction.}
    \label{fig:pipeline}
\end{figure*}

\section{Method}
\label{sec:method}

\subsection{Overview}
\label{sec:overview}
Given $(I_\text{before},I_\text{after})$ and $I_\text{input}$, PairStyle generates $I_\text{output}$ with the demonstrated appearance change and preserved input structure (Figure~\ref{fig:pipeline}). Qwen-Image-Edit's native multi-image interface concatenates VAE-encoded conditioning images with the noisy target latent. A frozen style encoder supplies patch tokens and pooled descriptors to local cross-attention and global modulation paths, respectively; LoRA adapts the DiT to integrate these signals.

\subsection{Dual-Path Pair Conditioning}
\label{sec:dualpath}

\paragraph{Style representations.}
We use a frozen SigLIP-SO400M encoder~\cite{zhai2023sigmoid} initialized with MegaStyle weights~\cite{gao2026megastyle}. Let $\mathcal{E}(\cdot)$ and $\bar{\mathcal{E}}(\cdot)$ denote its patch tokens and L2-normalized pooled feature, respectively. For the exemplar pair, we construct
\begin{equation}
\begin{aligned}
    \mathbf{S}_\text{token} = \text{Proj}\bigl(\text{Concat}[
    &\mathcal{E}(I_\text{before})+\mathbf{e}_\text{before},\\
    &\mathcal{E}(I_\text{after})+\mathbf{e}_\text{after}]\bigr)
    \in \mathbb{R}^{1\times 2N_p\times d},
\end{aligned}
\end{equation}
\begin{equation}
    \mathbf{s}_\text{global}
    = \text{Proj}_g\bigl(\text{Concat}[
    \bar{\mathcal{E}}(I_\text{before}),
    \bar{\mathcal{E}}(I_\text{after})]\bigr)
    \in \mathbb{R}^{1\times d_\text{enc}}.
\end{equation}
For the input image,
\begin{equation}
\begin{aligned}
    \mathbf{C}_\text{token}
    &= \text{Proj}(\mathcal{E}(I_\text{input})+\mathbf{e}_\text{input})
    \in \mathbb{R}^{1\times N_p\times d},\\
    \mathbf{c}_\text{global}
    &= \bar{\mathcal{E}}(I_\text{input})
    \in \mathbb{R}^{1\times d_\text{enc}}.
\end{aligned}
\end{equation}
Here $N_p$ is the number of patch tokens, $d_\text{enc}=1152$, and $d=3072$ is the DiT width. The learnable projections map token features to $d$ and the concatenated global pair feature back to $d_\text{enc}$. Role embeddings $\mathbf{e}_\text{before}$, $\mathbf{e}_\text{after}$, and $\mathbf{e}_\text{input}$ identify each image source and preserve the direction of the transformation.

\paragraph{Path A: local style attending.}
We insert a cross-attention layer after every $k$-th DiT block, with $k=4$. For a DiT with $L$ blocks, this gives $N_\text{CA}=\lfloor L/k\rfloor$ layers. Each layer uses the current DiT hidden states as queries and all style and input tokens as context:
\begin{equation}
\begin{aligned}
    \mathbf{K\!V}
    &= \text{Concat}[\mathbf{S}_\text{token},\mathbf{C}_\text{token}],\\
    \mathbf{h}'
    &= \mathbf{h}+\tanh(\alpha)\,
    \text{CrossAttn}(\mathbf{h},\mathbf{K\!V}).
\end{aligned}
\end{equation}
The learnable gate $\alpha$ is initialized to zero, so the new layer initially leaves the pretrained backbone unchanged. This path provides position-dependent access to the before, after, and input features, enabling local transfer of textures, colors, materials, and makeup details without discarding input structure.

\paragraph{Path B: global style modulation.}
To capture holistic changes in palette, illumination, and atmosphere, we predict a channel-wise affine transformation for every DiT block:
\begin{equation}
\begin{aligned}
    \mathbf{f}
    &= \text{Concat}[\mathbf{s}_\text{global},\mathbf{c}_\text{global}],\\
    (\boldsymbol{\gamma}_l,\boldsymbol{\beta}_l)
    &= \text{ModHead}_l(\text{MLP}(\mathbf{f})),\\
    \mathbf{h}^{(l)}
    &\leftarrow (1+\boldsymbol{\gamma}_l)\odot\mathbf{h}^{(l)}
    +\boldsymbol{\beta}_l,\quad l=1,\ldots,L.
\end{aligned}
\end{equation}
The two-layer MLP maps $2d_\text{enc}$ to a shared hidden representation, and each zero-initialized layer-wise modulation head predicts $2d$ modulation parameters for one block. Conditioning on both the exemplar and input descriptors lets the network adapt the global change to the input rather than impose an absolute target appearance.

\paragraph{Complementary conditioning.}
Path~A supplies spatial detail and Path~B controls global appearance. Role embeddings, ordered descriptor concatenation, and native image order encode transformation direction. Both paths are jointly optimized with native multi-image conditioning.

\subsection{Training Strategy}
\label{sec:training}

\paragraph{Parameter-efficient adaptation.}
We use Qwen-Image-Edit~\cite{wu2025qwen} as the frozen DiT backbone and attach rank-$64$ LoRA adapters~\cite{hu2022lora} to its attention and MLP projections. Together with the feature projections, cross-attention layers, and global style modulation network, the trainable components account for approximately $3\%$ of the backbone parameters.

\paragraph{Conditioning and objective.}
The VAE latents of $(I_\text{before},I_\text{after},I_\text{input})$ are kept clean at conditioning timestep $t=0$, while the target latent $\mathbf{z}_0=\text{VAE}(I_\text{output})$ is perturbed at $t\sim\mathcal{U}[0,1]$:
\begin{equation}
    \mathbf{z}_t=(1-t)\mathbf{z}_0+t\boldsymbol{\epsilon},
    \qquad \boldsymbol{\epsilon}\sim\mathcal{N}(\mathbf{0},\mathbf{I}).
\end{equation}
The model uses the fixed prompt ``Edit image 3 based on the transformation from image 1 to image 2.'' and is trained with the flow-matching loss
\begin{equation}
    \mathcal{L}
    =\mathbb{E}_{t,\boldsymbol{\epsilon}}
    \left\|
    \hat{\mathbf{v}}_\theta(\mathbf{z}_t,t;\mathcal{C})
    -(\boldsymbol{\epsilon}-\mathbf{z}_0)
    \right\|_2^2,
\end{equation}
where $\mathcal{C}$ collects the native multi-image input and both style-conditioning paths.

\paragraph{Implementation details.}
We train for $10$ epochs on approximately $68{,}000$ quadruplets using $16$ NVIDIA H20 GPUs, a per-device batch size of $1$, and $4$ gradient-accumulation steps, giving an effective batch size of $64$. AdamW uses a learning rate of $5\times10^{-5}$. Images are resized to at most $1024\times1024$, and gradient checkpointing is enabled. Local cross-attention uses an inner dimension of $1152$ with $8$ heads; the global style modulation MLP has hidden dimension $512$.

\begin{figure*}[t]
    \centering
    \includegraphics[width=\textwidth]{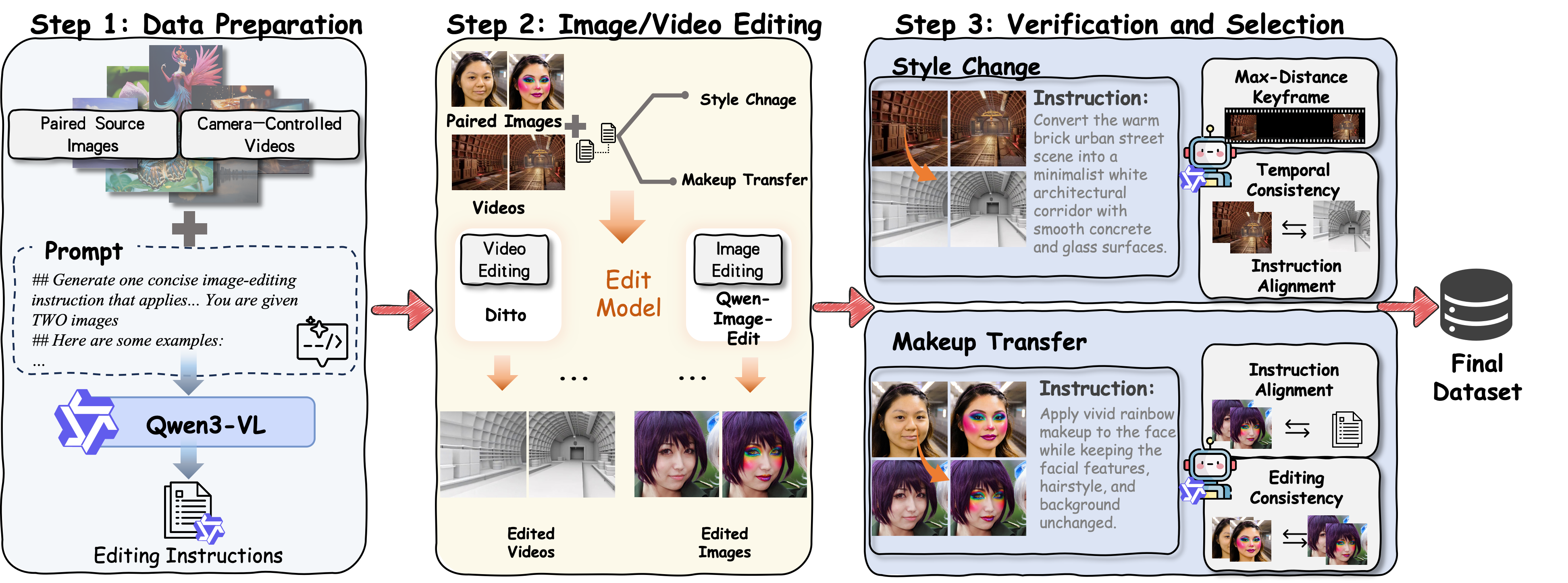}
    \caption{\textbf{Quadruplet construction.} Video editing with Ditto yields verified cross-view style pairs; keyword-driven Qwen-Image-Edit yields cross-identity makeup pairs. Combining transformation-consistent pairs produces 50K style-change and 18K makeup quadruplets.}
    \label{fig:dataset}
\end{figure*}

\section{Dataset Construction}
\label{sec:dataset}

We construct 68K quadruplets through video-based style editing and keyword-driven makeup editing (Figure~\ref{fig:dataset}).

\label{sec:dataset_preparation}

\paragraph{Style change.}
Independent images edited with the same prompt can realize inconsistent appearances. We therefore collect camera-controlled videos, whose temporal coherence allows a single transformation to remain consistent across changing views. The exemplar and query sources in each style-training quadruplet are deliberately two temporally separated views of the same scene, rather than different scenes. Qwen3-VL analyzes the videos and generates diverse instructions covering artistic styles, color grading, seasons, weather, and illumination~\cite{bai2025qwen3,gao2025devil,team2026dreamx,yang2026permavid,gu2026r2m}.

\paragraph{Makeup transfer.}
We use 7{,}000 high-quality FFHQ face images~\cite{karras2019style} and curate 1{,}000 keywords spanning lipstick shades, eyeshadow styles, blush patterns, and overall makeup looks. Each keyword forms an instruction of the form ``\{keyword\} makeup.'' For reproducible distributed sampling, every keyword--repetition combination has a deterministic seed. Image indices are sampled without replacement within each quadruplet, and each unordered source pair is checked against a shared registry; collisions are rejected and resampled. This ensures identity diversity within each quadruplet and prevents exact source-pair reuse across the dataset.

As shown in Figure~\ref{fig:dataset}, the style-change branch applies a single edit to an entire camera-controlled video. Temporally separated frames therefore undergo a consistent transformation while differing in viewpoint and layout, and verified frames form approximately 50{,}000 quadruplets. The makeup branch independently edits different face identities under the same makeup instruction and verifies that the resulting effect is consistent across identities, yielding approximately 18{,}000 quadruplets. Each retained training sample contains two complete before--after pairs that undergo the same transformation, giving a final dataset of approximately 68{,}000 quadruplets.


\section{Experiments}
\label{sec:experiments}
We compare transformation fidelity and content preservation on style change (Table~\ref{tab:style_change}), zero-shot ImgEdit (Table~\ref{tab:imgedit}), and makeup transfer (Table~\ref{tab:makeup}).

\begin{table*}[t]
\centering
{\small
\begin{tabular}{lccccccc}
\toprule
 & \multicolumn{2}{c}{\textbf{Style Fidelity (SF)}} & \multicolumn{2}{c}{\textbf{Content Preservation (CP)}} & \multicolumn{1}{c}{\textbf{TC}} & \multicolumn{2}{c}{\textbf{Target Alignment (TA)}} \\
\cmidrule(lr){2-3} \cmidrule(lr){4-5} \cmidrule(lr){6-6} \cmidrule(lr){7-8}
\textbf{Method} & Gram$\downarrow$ & CSD$\uparrow$ & Depth-PSNR$\uparrow$ & Depth-SSIM$\uparrow$ & $S_{\mathrm{visual}}\uparrow$ & LPIPS$\downarrow$ & DINO$\uparrow$ \\
\midrule
\multicolumn{8}{l}{\textit{Triplet-based methods}} \\
CSGO               & 1.8627 & 0.5590 & 19.4545 & 0.8337 & 0.3014 & 0.4044 & 0.7365 \\
InstantStyle & 1.0904 & \underline{0.6397} & 18.2533 & 0.8200 & 0.3568 & \underline{0.3674} & \underline{0.7661} \\
StyleShot       & \underline{0.9762} & 0.6129 & 15.0277 & 0.7411 & 0.3425 & 0.4122 & 0.7302 \\
USO                    & 1.1963 & 0.4293 & 19.7569 & 0.8348 & 0.2847 & 0.3801 & 0.7559 \\
\midrule
\multicolumn{8}{l}{\textit{Quadruplet-based methods}} \\
Edit Transfer & 1.4358 & 0.2148 & 19.7882 & 0.8462 & 0.2689 & 0.4105 & 0.7316 \\
RelationAdapter & 1.3548 & 0.3389 & \textbf{22.4600} & \textbf{0.8653} & 0.3246 & 0.3704 & 0.7637 \\
InstaManip     & 1.3156 & 0.4355 & 20.1188 & 0.8491 & \underline{0.3712} & 0.3784 & 0.7573 \\
\textbf{PairStyle (Ours)}               & \textbf{0.8245} & \textbf{0.7512} & \underline{20.5063} & \underline{0.8571} & \textbf{0.4387} & \textbf{0.3148} & \textbf{0.8082} \\
\bottomrule
\end{tabular}
}
\caption{Style-change results on 200 ideal quadruplets. Best and second-best values are \textbf{bold} and \underline{underlined}.}
\label{tab:style_change}
\end{table*}

\begin{table*}[t]
\centering
{\small
\begin{tabular}{lccccccc}
\toprule
 & \multicolumn{2}{c}{\textbf{Transfer Quality (TQ)}} & \multicolumn{2}{c}{\textbf{Content Preservation (CP)}} & \multicolumn{1}{c}{\shortstack{\textbf{Transformation}\\\textbf{Consistency (TC)}}} & \multicolumn{2}{c}{\textbf{Target Alignment (TA)}} \\
\cmidrule(lr){2-3} \cmidrule(lr){4-5} \cmidrule(lr){6-6} \cmidrule(lr){7-8}
\textbf{Method} & CSD$\uparrow$ & Aes$\uparrow$ & ID$\uparrow$ & SSIM$\uparrow$ & $S_{\mathrm{visual}}\uparrow$ & LPIPS$\downarrow$ & DINO$\uparrow$ \\
\midrule
\multicolumn{8}{l}{\textit{Triplet-based methods}} \\
FLUX-Makeup        & 0.5271 & 5.0285 & 0.9183 & \underline{0.8137} & 0.3556 & 0.2127 & 0.9106 \\
Stable-Makeup  & \underline{0.5778} & 5.0218 & 0.9271 & 0.8092 & \underline{0.3897} & \underline{0.1949} & \underline{0.9178} \\
FRAM                     & 0.5483 & \underline{5.0917} & \underline{0.9348} & 0.8092 & 0.3742 & 0.2015 & 0.9142 \\
SHMT                     & 0.4075 & 4.2505 & 0.9092 & 0.6170 & 0.2614 & 0.2843 & 0.8724 \\
\midrule
\multicolumn{8}{l}{\textit{Quadruplet-based methods}} \\
Edit Transfer   & 0.3980 & 4.5801 & 0.9021 & 0.2095 & 0.2198 & 0.4812 & 0.7529 \\
RelationAdapter & 0.4022 & 4.6063 & 0.9005 & 0.3010 & 0.2467 & 0.4365 & 0.7786 \\
InstaManip         & 0.4311 & 4.6252 & 0.9054 & 0.4894 & 0.3015 & 0.3518 & 0.8327 \\
\textbf{PairStyle (Ours)}                   & \textbf{0.5859} & \textbf{5.2248} & \textbf{0.9526} & \textbf{0.8304} & \textbf{0.4215} & \textbf{0.1784} & \textbf{0.9291} \\
\bottomrule
\end{tabular}
}
\caption{Makeup-transfer results on 200 test quadruplets. Best and second-best values are \textbf{bold} and \underline{underlined}.}
\label{tab:makeup}
\end{table*}

\subsection{Experimental Setup}
\label{sec:experimental_setup}

\paragraph{Evaluation tasks and test sets.}
We evaluate three sets of 200 samples each. \textbf{Ideal style-change quadruplets} contain aligned query targets and complete exemplar/query pairs from distinct held-out videos and scenes, removing training-time temporal correspondence. They cover artistic styles, color grading, materials, seasons, weather, and illumination. \textbf{Re-paired ImgEdit}~\cite{ye2026imgedit} combines independently edited triplets sharing a prompt, using one pair as the exemplar and the other source as the query. The independently generated query target is not uniquely aligned with the exemplar, so only ground-truth-free metrics apply. No ImgEdit data enter training or fine-tuning. \textbf{Makeup quadruplets} pair different identities edited under one instruction (Section~\ref{sec:dataset}). Test videos, transformation/makeup keywords, and face identities are held out; face embeddings and manual inspection verify identity disjointness.

\paragraph{Compared methods.}
Edit Transfer~\cite{chen2025edit}, RelationAdapter~\cite{gong2026relationadapter}, and InstaManip~\cite{lai2025unleashing} receive before--after exemplars on both tasks. Triplet baselines receive $I_\text{after}$: CSGO~\cite{xing2024csgo}, InstantStyle~\cite{wang2024instantstyle}, StyleShot~\cite{gao2025styleshot}, and USO~\cite{wu2025uso} for style change; FLUX-Makeup~\cite{zhu2025flux}, Stable-Makeup~\cite{zhang2025stablemakeup}, FRAM~\cite{gao2026diffusion}, and SHMT~\cite{sun2024shmt} for makeup. PairEdit~\cite{lu2026pairedit} requires per-exemplar LoRA optimization and is excluded from our direct, unseen-transformation protocol.

We follow native interfaces: RelationAdapter/InstaManip use VLM-generated transformation instructions, Edit Transfer its official four-panel prompt, and CSGO a BLIP input caption~\cite{li2022blip}. Other style baselines use default prompts; makeup methods require no text. PairStyle always uses ``Edit image 3 based on the transformation from image 1 to image 2,'' so its transformation signal is entirely visual.

\paragraph{Metrics.}
To measure transfer of the relative visual change demonstrated by the exemplar, we report \emph{Visual CLIP Similarity} ($S_{\mathrm{visual}}$, $\uparrow$) from Visual Instruction Inversion~\cite{nguyen2023visual}.
Let $F_{\mathrm{CLIP}}(\cdot)$ denote the L2-normalized embedding of a frozen OpenAI CLIP ViT-L/14 encoder~\cite{radford2021learning}.
For output $\hat I_{\text{output}}$,
\begin{equation}
\label{eq:s_visual}
\begin{aligned}
S_{\mathrm{visual}}=\cos\bigl(&F_{\mathrm{CLIP}}(I_{\text{after}})
-F_{\mathrm{CLIP}}(I_{\text{before}}),\\
&F_{\mathrm{CLIP}}(\hat I_{\text{output}})
-F_{\mathrm{CLIP}}(I_{\text{input}})\bigr).
\end{aligned}
\end{equation}
This metric compares the directions of exemplar and query feature changes rather than absolute output--reference similarity and is used for both style change and makeup transfer.
For style change, \emph{Gram Distance} (Gram, $\downarrow$) compares VGG-19 Gram matrices~\cite{gatys2015neural} of the output and $I_{\text{after}}$, while \emph{CSD} ($\uparrow$) measures similarity in a content--style decomposed space~\cite{somepalli2024measuring}.
\emph{Depth-PSNR} and \emph{Depth-SSIM} ($\uparrow$)~\cite{wang2004image} measure structural preservation between input and output depth maps extracted by MiDaS~\cite{ranftl2022towards}.
On the aligned quadruplet sets for both tasks, \emph{LPIPS} ($\downarrow$)~\cite{zhang2018unreasonable} and DINO feature cosine similarity (\emph{DINO}, $\uparrow$)~\cite{caron2021emerging} measure perceptual and semantic alignment with $I_{\text{output}}$, respectively.
They are omitted for re-paired ImgEdit because its independently edited query image is not uniquely aligned with the exemplar-specific realization.
VGG-19 and CSD are independent of PairStyle's MegaStyle/SigLIP encoder and Qwen-Image-Edit backbone, avoiding metric--model coupling.
For makeup transfer, CSD measures makeup similarity, LAION \emph{Aesthetic Score} (Aes, $\uparrow$)~\cite{schuhmann2022laion} measures visual quality, \emph{ID Score} ($\uparrow$) measures ArcFace similarity~\cite{deng2019arcface}, and \emph{SSIM} ($\uparrow$) measures structural preservation.
For ablations among models sharing the same encoder, we additionally report the MegaStyle Score~\cite{gao2026megastyle}.

\subsection{Style Change}
\label{sec:style_transfer}

\paragraph{Quantitative results.}
PairStyle leads both style metrics, improving Gram by 15.5\% and CSD by 17.4\% over the respective runners-up (Table~\ref{tab:style_change}). It also leads $S_{\mathrm{visual}}$, LPIPS, and DINO, while exceeding every triplet baseline on both depth metrics. RelationAdapter's stronger depth preservation accompanies substantially weaker style fidelity, indicating under-editing. These results favor evaluating structure jointly with transformation fidelity.

\begin{figure*}[t]
    \centering
    \includegraphics[width=0.97\textwidth]{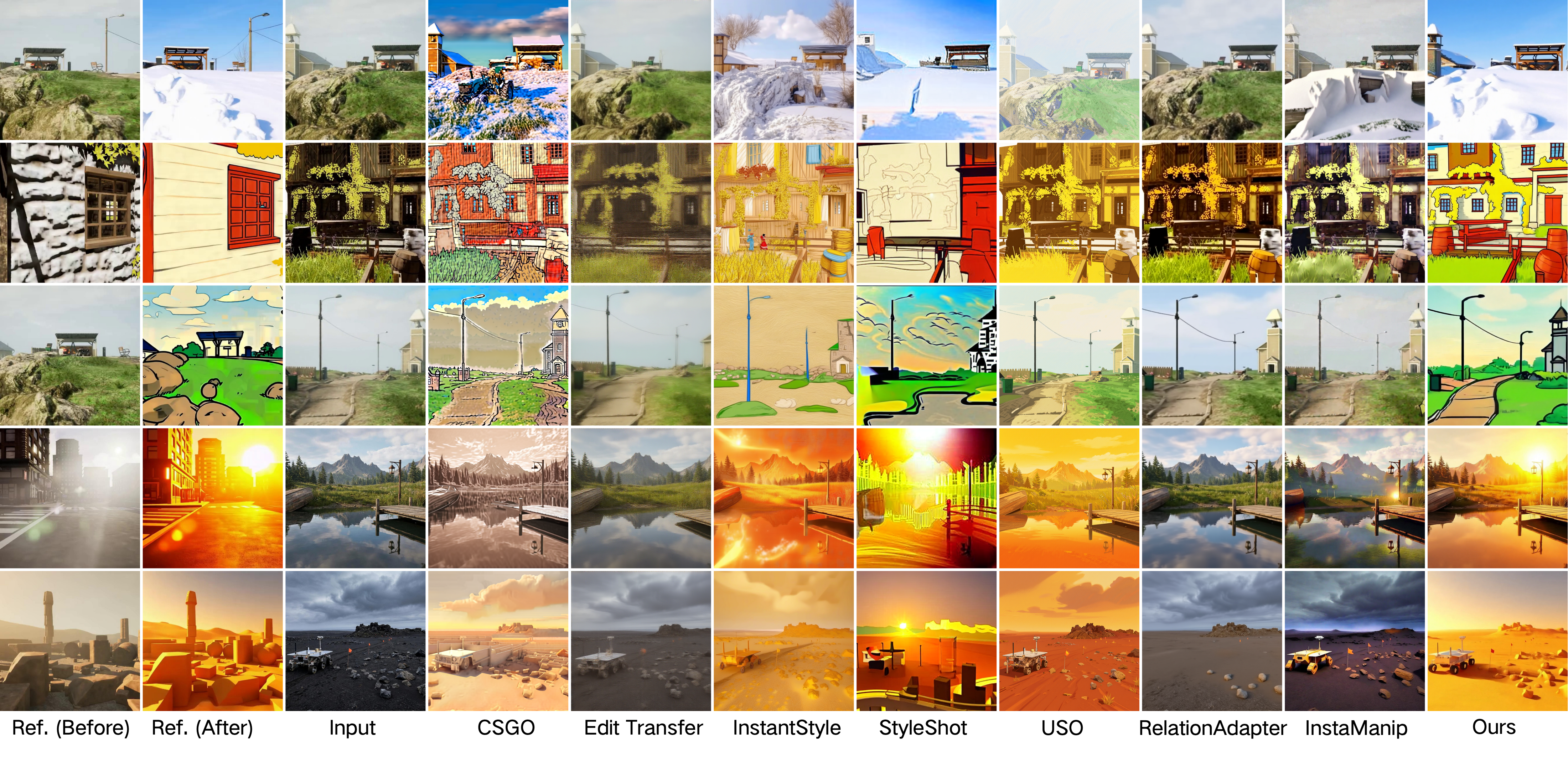}
    \caption{
        \textbf{Style-change comparison.} Rows show exemplars, inputs, and outputs. PairStyle transfers the demonstrated transformation while preserving input structure.
    }
    \label{fig:style_comp}
\end{figure*}

\paragraph{Qualitative results.}
Figure~\ref{fig:style_comp} shows triplet baselines must infer style from $I_{\text{after}}$ alone and may introduce reference content, excessive stylization, or structural distortion.
Although the shared quadruplet baselines observe the complete exemplar, they often retain the input appearance with only weak tonal changes.
PairStyle consistently recovers transformations such as snow coverage, flat-color abstraction, and warm sunset palettes across unrelated scenes while maintaining their spatial layouts.

\paragraph{Public-benchmark generalization.}
Table~\ref{tab:imgedit} evaluates the same methods under the ground-truth-free re-pairing protocol on ImgEdit.
PairStyle again achieves the best Gram and CSD scores, improving over StyleShot by 8.3\% and 11.7\%, respectively, and ranks second on both content metrics.
Edit Transfer's high content scores coincide with the weakest style fidelity, while StyleShot shows the opposite trade-off.
PairStyle remains competitive on both axes without ImgEdit fine-tuning, supporting its generalization beyond our data distribution.

\begin{table}[t]
\centering
{\small
\begin{tabular}{@{}lcccc@{}}
\toprule
 & \multicolumn{2}{c}{\textbf{Style}} & \multicolumn{2}{c}{\textbf{Structure}} \\
\cmidrule(lr){2-3} \cmidrule(lr){4-5}
\textbf{Method} & Gram$\downarrow$ & CSD$\uparrow$ & D-PSNR$\uparrow$ & D-SSIM$\uparrow$ \\
\midrule
\multicolumn{5}{l}{\textit{Triplet-based methods}} \\
CSGO               & 1.9529 & 0.4591 & 17.2419 & 0.8046 \\
InstantStyle & 2.1342 & 0.4549 & 17.1653 & 0.8139 \\
StyleShot       & \underline{1.5523} & \underline{0.5625} & 13.8105 & 0.7222 \\
USO                    & 2.0725 & 0.3083 & 16.9122 & 0.8123 \\
\midrule
\multicolumn{5}{l}{\textit{Quadruplet-based methods}} \\
Edit Transfer & 2.5983 & 0.1323 & \textbf{20.4779} & \textbf{0.8589} \\
RelationAdapter & 2.3611 & 0.2649 & 18.8323 & 0.8436 \\
InstaManip     & 2.5137 & 0.3754 & 19.0330 & 0.8362 \\
\textbf{PairStyle}               & \textbf{1.4237} & \textbf{0.6284} & \underline{19.8654} & \underline{0.8512} \\
\bottomrule
\end{tabular}
}
\caption{Zero-shot ImgEdit results (200 samples). D-PSNR/SSIM denote depth metrics. Bold/underlined: best/second best.}
\label{tab:imgedit}
\end{table}

\subsection{Makeup Transfer}
\label{sec:makeup}

\paragraph{Results.}
Table~\ref{tab:makeup} compares PairStyle with the three shared quadruplet baselines and four makeup-specific triplet methods.
PairStyle achieves the best results on every metric, including identity preservation.
In particular, it improves CSD over Stable-Makeup from 0.5778 to 0.5859, Aes over FRAM from 5.0917 to 5.2248, and SSIM over FLUX-Makeup from 0.8137 to 0.8304.
It also raises the ID Score from 0.9348 to 0.9526 over the strongest makeup-specific baseline (1.9\% relative), while the shared quadruplet baselines cluster near 0.90, trailing all makeup-specific methods.
It further improves $S_{\mathrm{visual}}$ from 0.3897 to 0.4215 (8.2\%), reduces LPIPS from 0.1949 to 0.1784 (8.5\%), and increases DINO from 0.9178 to 0.9291 (1.2\%) over the respective second-best methods.
The shared quadruplet baselines obtain markedly lower transfer quality, ID Score, and SSIM, showing that access to an exemplar pair alone is insufficient without transformation-specific conditioning.
PairStyle therefore transfers makeup more faithfully than specialized triplet methods while also achieving the highest identity and facial-structure preservation.

\begin{table}[t]
\centering
{\small
\begin{tabular}{@{}lcc@{}}
\toprule
Criterion & Preference (\%) & $\alpha$ \\
\midrule
\multicolumn{3}{l}{\textit{Style change}} \\
Transformation fidelity & 71.4/14.2/14.4 & 0.487 \\
Content preservation & 62.8/20.6/16.6 & 0.523 \\
Visual quality & 68.5/16.3/15.2 & 0.506 \\
\midrule
\multicolumn{3}{l}{\textit{Makeup transfer}} \\
Transformation fidelity & 73.2/13.5/13.3 & 0.541 \\
Content preservation & 66.4/18.1/15.5 & 0.558 \\
Visual quality & 70.1/15.2/14.7 & 0.529 \\
\bottomrule
\end{tabular}
}
\caption{Human preferences on 50 cases/task, ordered as PairStyle/baseline/tie; $\alpha$: Krippendorff's agreement. Values are macro-averaged.}
\label{tab:human_preference}
\end{table}

\subsection{Blind Paired Human Preference Study}
\label{sec:human_study}
Twenty evaluators compare PairStyle with baselines on 50 cases per task, choosing PairStyle, baseline, or tie for transformation fidelity, content preservation, and visual quality.

PairStyle is preferred in 62.8--71.4\% of style-change judgments and 66.4--73.2\% of makeup judgments across all criteria (Table~\ref{tab:human_preference}).
Transformation fidelity shows the largest margins, consistent with the leading $S_{\mathrm{visual}}$ and style-fidelity scores in Tables~\ref{tab:style_change} and~\ref{tab:makeup}.
The smaller style-change content margin reflects occasional preferences for under-editing baselines, whereas the stronger makeup margin aligns with PairStyle's ID Score advantage.
Visual-quality preferences also track the Aes and LPIPS results, and Krippendorff's $\alpha$ indicates moderate agreement for both tasks ($\approx0.51$ and $\approx0.54$).

\subsection{Ablation Study}
\label{sec:ablation}

We ablate PairStyle on the style-change test set. Ab0 uses the frozen backbone; Ab1 removes the exemplar from the native DiT input; Ab2 replaces Ab6's quadruplet supervision with matched triplets; Ab3 uses SigLIP2-Base~\cite{tschannen2025siglip}; Ab4 and Ab5 remove Paths A and B, respectively; and Ab6 retains only LoRA-based native multi-image conditioning.

\begin{table}[!tb]
\centering
{\small
\begin{tabular}{@{}lcccc@{}}
\toprule
 & \multicolumn{2}{c}{\textbf{Style}} & \multicolumn{2}{c}{\textbf{Structure}} \\
\cmidrule(lr){2-3} \cmidrule(lr){4-5}
\textbf{Variant} & MegaStyle$\uparrow$ & CSD$\uparrow$ & D-PSNR$\uparrow$ & D-SSIM$\uparrow$ \\
\midrule
\textbf{Full}                    & \textbf{0.8014} & \textbf{0.7512} & \textbf{20.5063} & \textbf{0.8571} \\
Ab0          & 0.7146          & 0.5813          & 18.9367          & 0.8061 \\
Ab1                   & 0.7562          & 0.6605          & 19.7868          & \underline{0.8498} \\
Ab2                    & 0.7412          & 0.6473          & 19.2873          & 0.8154 \\
Ab3                  & 0.7856          & \underline{0.7458} & 17.9786       & 0.8129 \\
Ab4                             & 0.7752          & 0.6981          & \underline{20.0175} & 0.8402 \\
Ab5                             & \underline{0.7893} & 0.7264       & 19.8341          & 0.8365 \\
Ab6                & 0.7641          & 0.6752          & 19.5820          & 0.8296 \\
\bottomrule
\end{tabular}
}
\caption{Style-change ablation. Variants are defined in the text; D-PSNR/SSIM denote depth metrics.}
\label{tab:ablation}
\end{table}

\paragraph{Analysis.}
The frozen backbone (Ab0) is transformation-sensitive but achieves only 0.5813 CSD; quadruplet LoRA adaptation (Ab6) raises it to 0.6752 and improves every metric.
Removing the exemplar from the DiT input (Ab1) lowers CSD from 0.7512 to 0.6605, while matched triplet supervision (Ab2) underperforms Ab6 throughout.
These results validate native exemplar conditioning and quadruplet supervision.

The generic encoder (Ab3) slightly reduces style scores but sharply degrades depth metrics, indicating weaker style--structure disentanglement.

Ab6 already exceeds the best external triplet baseline in CSD (0.6752 vs.\ 0.6397; Table~\ref{tab:style_change}).
Path~B mainly improves structure, while Path~A gives larger style gains.
Their combination leads every metric, improving CSD by 11.3\% and Depth-PSNR by 4.7\% over Ab6 and confirming their complementarity.

\section{Conclusion}
\label{sec:conclusion}

We presented \textbf{PairStyle}, a style-specialized quadruplet framework that transfers transformations demonstrated by before--after exemplars. Dual-Path Pair Conditioning models local and global style changes, while our transformation-consistent dataset supports training across style and makeup transfer. Experiments demonstrate strong transformation fidelity and content preservation, including consistent identity-preservation gains on makeup transfer, validating the quadruplet formulation and dual-path design.


\section*{Acknowledgments}
The work was supported by the National Natural Science Foundation of China (Grant No. 62471287).

\bibliography{aaai2027}

\end{document}